\documentclass[letterpaper]{article} % DO NOT CHANGE THIS
\usepackage{aaai2027}  % DO NOT CHANGE THIS
\usepackage[hyphens]{url}  % DO NOT CHANGE THIS
\usepackage{graphicx} % DO NOT CHANGE THIS
\usepackage{natbib}  % DO NOT CHANGE THIS AND DO NOT ADD ANY OPTIONS TO IT
\usepackage{caption} % DO NOT CHANGE THIS AND DO NOT ADD ANY OPTIONS TO IT
\usepackage{booktabs}
\usepackage{amsmath}
\usepackage{amssymb}
\usepackage{multirow}
\title{StreamOcc: 4D Gaussian Splatting for Stream Occupancy Forecasting}
\author{
    Ye Wu\textsuperscript{\rm 1,\rm 3 \equalcontrib},
    Ruiqi Song\textsuperscript{\rm 2,\rm 3 \equalcontrib},
    Nanxin Zeng\textsuperscript{\rm 1},
    Junjie Cheng\textsuperscript{\rm 1},
    Ximiao Li\textsuperscript{\rm 1},
    Yunfeng Ai\textsuperscript{\rm 1,\rm 3}\corresponding
}
\affiliations{
    \textsuperscript{\rm 1}School of Artificial Intelligence, University of Chinese Academy of Sciences\\
    \textsuperscript{\rm 2}Institute of Automation, Chinese Academy of Sciences \quad
    \textsuperscript{\rm 3}Waytous Inc.\\
    \{wuye23, zengnanxin24, chengjunjie25, liximiao26\}@mails.ucas.ac.cn, 
    ruiqi.song@ia.ac.cn, aiyunfeng@ucas.ac.cn.
}

\begin{document}

\maketitle

\begin{abstract}
Vision-based 4D occupancy forecasting provides future scene states for autonomous-driving planning. Existing methods typically predict discrete future frames through latent transition or motion propagation, making them sensitive to accumulated errors and fixed output timestamps. We propose StreamOcc, a direct 4D field modeling framework that represents the forecasting interval using structured 4D Gaussian primitives. Historical multi-view image features and the current ego state are used to iteratively refine Gaussian queries and anchors, forming a unified spatio-temporal field. Semantic occupancy at multiple target timestamps can then be sampled independently and in parallel without autoregressive rollout. The refined ego-state representation also supports future trajectory prediction. Experiments on Occ3D-nuScenes show that StreamOcc achieves the best average semantic mIoU among the compared methods, strong motion planning performance, and an inference speed of 8.0 FPS.
\end{abstract}

\begin{links}
    \link{Code}{https://github.com/jupwalker/StreamOcc}
\end{links}

\section{Introduction}

4D occupancy forecasting aims to predict the temporal evolution of 3D scenes from historical observations. This capability is important for autonomous driving because it provides future scene states for motion planning and decision-making. Although occupancy supervision is typically provided as voxel grids at discrete timestamps, the physical world evolves continuously in space and time. A suitable representation should therefore capture the future scene as a unified spatio-temporal process rather than a collection of isolated predictions.

\begin{figure}[t!]
  \centering
  \includegraphics[width=\linewidth]{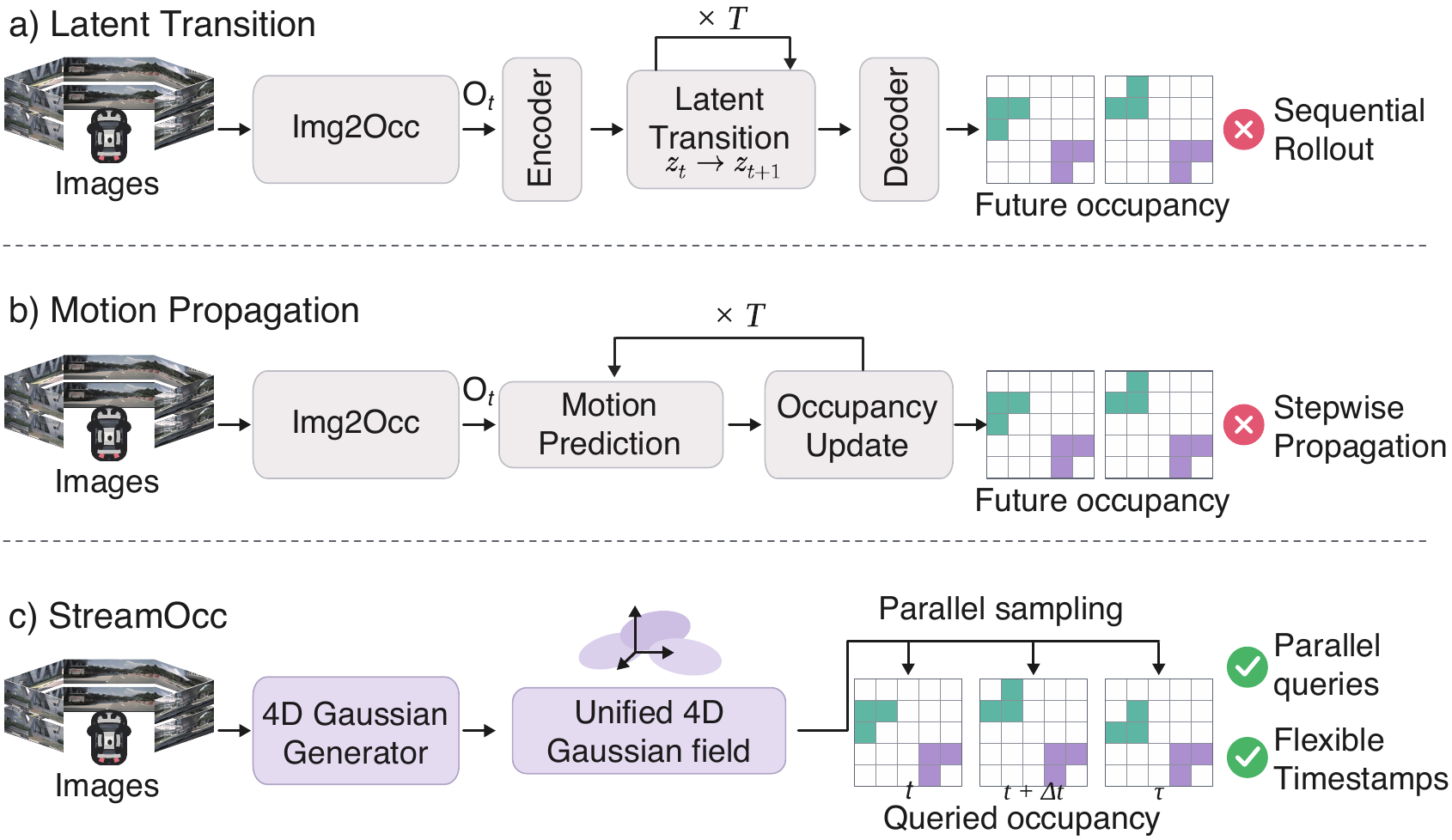}
  \caption{Comparison of occupancy forecasting paradigms: (a) latent transition, (b) motion propagation, and (c) our direct 4D field modeling, which enables parallel sampling from a unified 4D Gaussian representation.}
  \label{fig:streamocc_head}
  % \Description{A woman and a girl in white dresses sit in an open car.}
% \vspace{-8mm}
\end{figure}

Existing approaches mainly follow two forecasting paradigms. Latent-transition methods \cite{occworld,renderworld,occllama,t3former,i2,gwm} encode historical observations into latent representations and propagate them over time before decoding future occupancy, as illustrated in Fig.~\ref{fig:streamocc_head}(a). While effective at modeling temporal dependencies, iterative state transitions can accumulate prediction errors, weaken long-horizon consistency, and increase inference cost. Motion-propagation methods \cite{dfit-occworld,gaussianad} instead predict deformation or motion fields to transform the current scene into future states, as shown in Fig.~\ref{fig:streamocc_head}(b). These methods establish explicit temporal correspondences, but estimating accurate frame-to-frame transformations remains difficult without direct motion supervision \cite{4dgs1}. More importantly, both paradigms generally produce occupancy at a predefined set of discrete timestamps.

Gaussian representations provide a promising alternative because they model scenes using sparse and spatially continuous primitives. Their effectiveness has been demonstrated in 3D occupancy prediction \cite{gaussianformer,gaussianformer-2,gaussianworld,superquadricocc}. However, existing Gaussian-based forecasting methods still represent future scenes as sequences of 3D Gaussian states. GaussianAD \cite{gaussianad} obtains future occupancy by warping the current prediction, whereas GWM \cite{gwm} autoregressively predicts future 3D Gaussians. Consequently, the temporal modeling capability of Gaussian primitives has not been fully exploited for occupancy forecasting.
To address this limitation, we propose StreamOcc, a direct 4D field modeling framework based on 4D Gaussians, as illustrated in Fig.~\ref{fig:streamocc_head}(c). Instead of transitioning a latent state or propagating the current 3D scene, StreamOcc directly constructs a unified Gaussian field over the entire forecasting interval. Each primitive is defined by spatial and temporal attributes that determine its contribution at different locations and timestamps. Historical multi-view image features and the current ego state are used to iteratively refine the Gaussian queries and anchors, producing an explicit representation of future scene evolution.

Once the future Gaussian field is constructed, semantic occupancy at any target timestamp can be obtained directly through Gaussian-to-voxel sampling. This design separates future-scene modeling from occupancy output generation, allowing multiple timestamps to be queried in parallel without autoregressive rollout or changes to the prediction network. The ego-state representation is further decoded to predict the future trajectory of the ego vehicle, enabling occupancy forecasting and motion planning within the same framework.

Our main contributions are summarized as follows:

\begin{itemize}
\item We introduce a structured 4D Gaussian representation for occupancy forecasting, modeling future scene evolution within a unified spatio-temporal field.

\item We develop StreamOcc, an end-to-end framework that constructs the future Gaussian field from historical multi-view images and supports parallel occupancy sampling at flexible target timestamps.

\item Experiments on Occ3D-nuScenes show that StreamOcc achieves the best average semantic mIoU among the compared methods, with strong long-horizon forecasting and motion planning performance at 8.0 FPS.
\end{itemize}

\section{Related Work}

\subsection{Gaussian-based 3D Occupancy Prediction}

Gaussian representations have emerged as effective sparse primitives for 3D occupancy prediction. GaussianFormer \cite{gaussianformer} introduces Gaussian queries for occupancy modeling, while subsequent works improve primitive allocation and geometric expressiveness through probabilistic superposition, graph modeling, and superquadric parameterizations \cite{gaussianformer-2,graphgsocc,superquadricocc,quadricformer,superocc}. Temporal extensions associate 3D Gaussians across observations or improve their initialization \cite{gaussianworld,s2go}, and differentiable rendering enables additional semantic and depth supervision \cite{gsrender,gaussrender,gaussianocc,gaussianflowocc,odg}. Despite these advances, the primitives remain spatial 3D representations for individual scene states and do not directly describe continuous future evolution.

\begin{figure*}
  \centering
  \includegraphics[width=\textwidth]{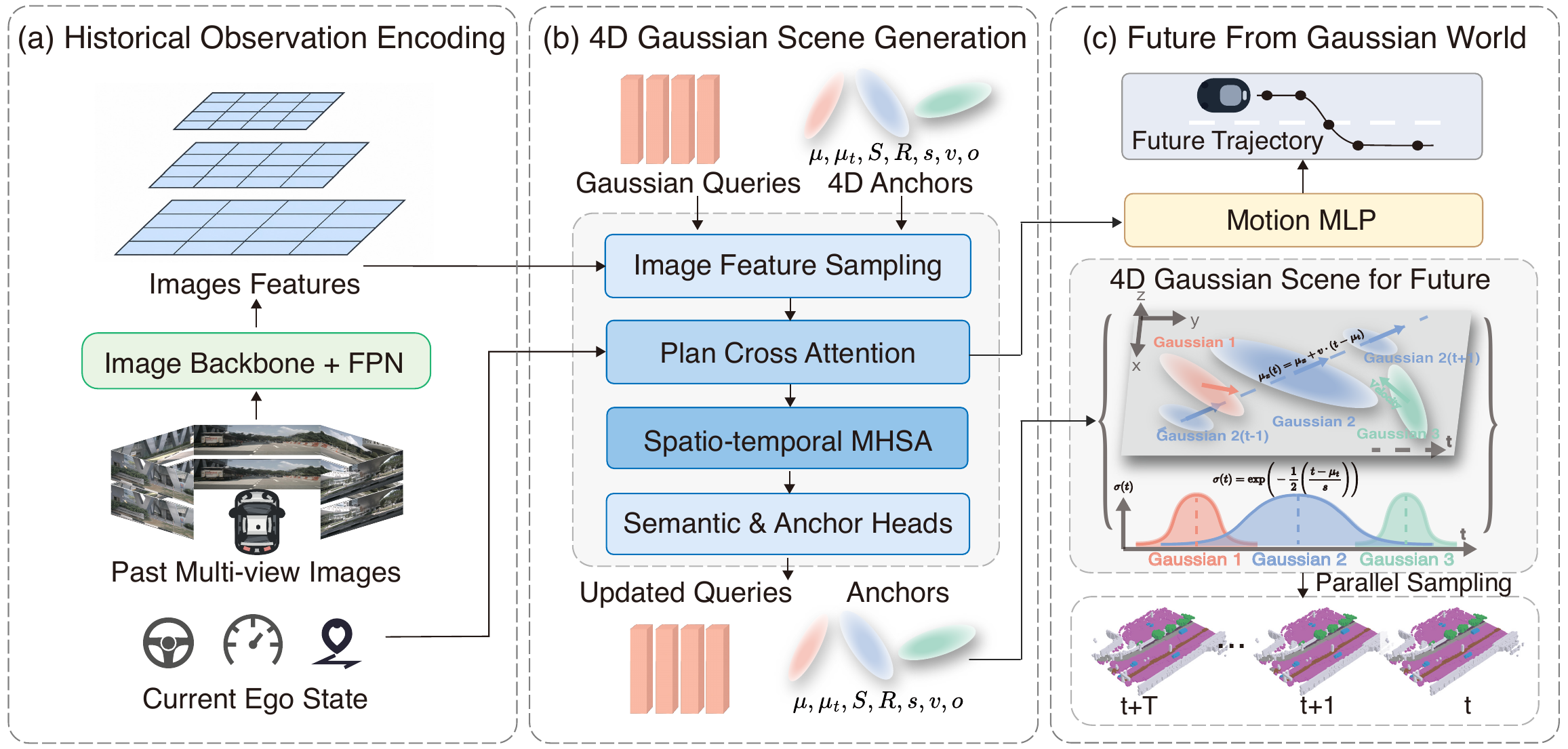}
  \caption{Overview of StreamOcc. Historical image features and the current ego state refine Gaussian queries and anchors into a 4D future-scene representation for occupancy sampling and ego-trajectory prediction.}
  \label{fig:frameworld}
\end{figure*}

\subsection{4D Occupancy Forecasting}

Existing 4D occupancy forecasting methods commonly encode scenes into compact latent representations and predict future states through token generation or frame-wise transitions \cite{occworld,occllama,occllm,renderworld,dome,come,i2,t3former}. These representations range from discrete VQ-VAE tokens \cite{vqvae} and language-model-based dynamics \cite{llama} to continuous occupancy encodings and triplanes. Although effective, their encode--transition--decode pipelines produce predefined future states and can be sensitive to detail loss or accumulated transition errors.

Other methods propagate current representations through sparse queries, temporal compensation, or explicit deformation \cite{sparseworld,sparseworld-tc,dfit-occworld}. They improve efficiency and short-term consistency, but still rely on predefined output timestamps or learned transformations between scene states.

GaussianAD \cite{gaussianad} and GWM \cite{gwm} introduce Gaussian representations into this task through occupancy-flow warping and autoregressive 3D Gaussian prediction, respectively. Both retain frame-wise 3D Gaussian states. In contrast, StreamOcc represents the entire future interval with a continuous 4D Gaussian field, separating future-scene modeling from occupancy sampling.
\section{Method}
% \subsection{Preliminary}
% % \subsection{4D Gaussian Representation}
% In this section, we define the 4D Gaussian representation as the fundamental building block of our framework. Each Gaussian is parameterized by its spatial mean, covariance, temporal center, and velocity attributes. This formulation allows the model to capture both the spatial structure and temporal evolution of dynamic objects in the scene. By representing the environment with a set of such 4D Gaussians, we can compactly encode occupancy information and motion characteristics, which provides a flexible and differentiable representation suitable for downstream prediction tasks.
\subsection{Overview}

As shown in Fig.~\ref{fig:frameworld}, StreamOcc constructs a 4D Gaussian field from historical multi-view images and the current ego state. An image backbone extracts multi-frame, multi-view, and multi-scale features. Learnable Gaussian queries aggregate image and ego-state information and iteratively refine their associated anchors to form the future scene representation. The model samples the resulting field at target timestamps to predict semantic occupancy and decodes a scene-aware planning embedding to predict the future ego trajectory.

\subsection{4D Gaussian Primitives}

StreamOcc represents the future scene using Gaussian primitives with explicit spatial and temporal attributes. Each primitive contains seven learnable parameters: spatial center $\mu_i$, temporal center $\mu_{t,i}$, duration $s_i$, velocity $v_i$, scale $S_i$, orientation $R_i$, and opacity $o_i$. The spatial center $\mu_i$ specifies the position of the Gaussian at its temporal center $\mu_{t,i}$, while the duration $s_i$ determines its effective temporal range.

We adopt a moving ego-centric coordinate system, where the ego vehicle remains stationary and all Gaussian positions and motions are relative, requiring no explicit ego-motion compensation. Consequently, physical staticness does not determine relative motion, so we make no explicit static--dynamic distinction.

Considering the motion characteristics of autonomous-driving scenes, we constrain both velocity and rotation to the ground plane. Specifically, the velocity is parameterized as $v_i=(v_{x,i},v_{y,i},0)$, and the orientation is represented by a yaw rotation around the vertical axis. This planar parameterization removes unnecessary degrees of freedom because most traffic participants move parallel to the ground.

At a target time $t_0$, the spatial center of Gaussian $i$ is calculated as

\begin{equation}
    \mu_i(t_0)
    =
    \mu_i + v_i(t_0-\mu_{t,i}).
    \label{eq:gs_motion}
\end{equation}

This motion function uses $\mu_{t,i}$ as the temporal reference and translates the Gaussian according to its temporal offset. Although each primitive follows a linear displacement, it is not required to represent the complete physical trajectory of an individual object. Instead, complex scene evolution can be modeled by aggregating the combined responses of multiple primitives.

The spatial shape of each Gaussian is determined by its scale and orientation. Its covariance is factorized as $\Sigma_i=R_iS_iS_i^\top R_i^\top$, where $S_i$ is a diagonal scaling matrix and $R_i$ is the yaw rotation matrix. Based on the time-dependent center, the spatial response at location $x_0$ is

\begin{equation}
    G_i(x_0\mid t_0)
    =
    \exp\left[-\frac{1}{2}
    \left\lVert x_0-\mu_i(t_0)\right\rVert_{\Sigma_i^{-1}}^2\right].
\end{equation}

The scale and orientation remain fixed over time, while the center changes according to Equation~\eqref{eq:gs_motion}. This design separates spatial geometry from temporal motion and avoids coupling the scale or orientation with the velocity parameter.

In addition to spatial motion, each Gaussian has a temporal response that controls when it contributes to the future scene:

\begin{equation}
    \sigma_i(t_0)
    =
    \exp\left[
    -\frac{1}{2}
    \left(
    \frac{t_0-\mu_{t,i}}{s_i}
    \right)^2
    \right].
\end{equation}

The response reaches its maximum at $\mu_{t,i}$ and gradually decreases as the temporal distance increases. Consequently, the model can adjust both the active time and temporal extent of each primitive through $\mu_{t,i}$ and $s_i$.

Finally, the spatial response and temporal response are combined with the learned opacity:

\begin{equation}
    w_i(x_0,t_0)
    =
    o_iG_i(x_0\mid t_0)\sigma_i(t_0).
    \label{eq:before_agg}
\end{equation}

The resulting contribution is determined jointly by the spatial and temporal coordinates. We therefore refer to this representation as a 4D Gaussian primitive. The velocity $v_i$ controls its spatio-temporal support rather than serving as an explicitly supervised physical velocity. By combining multiple such primitives, StreamOcc can represent complex scene changes without establishing one-to-one correspondence between Gaussians and physical objects.
\subsection{4D Gaussian Scene Generation}
We iteratively optimize the initial Gaussian queries and anchors using image features and an ego-state-derived planning embedding, gradually forming an expressive representation of the future scene. In our formulation, a Gaussian query is a latent feature token used to aggregate image and planning-related information, while a Gaussian anchor stores the explicit attributes of a 4D Gaussian primitive. Each query controls a group of anchors. Its feature is refined through feature sampling and attention and then decoded into parameter offsets that update the associated anchors. Therefore, queries serve as context carriers, whereas anchors constitute the explicit 4D Gaussian field used for occupancy sampling.

Specifically, each Gaussian query is defined as a learnable 256-dimensional feature vector, and each query is associated with several Gaussian anchors. Following a coarse-to-fine strategy, the number of Gaussians associated with each query increases across layers, allowing the model to progressively refine the future scene representation.

At each update, a Gaussian query first samples information from multi-frame, multi-view, and multi-scale image features, followed by an adaptive mixing module that fuses the sampled features into the query representation.

Subsequently, the planning embedding attends to the Gaussian queries through cross-attention, where the planning embedding serves as the query and the Gaussian queries serve as the keys and values. The resulting scene-aware planning embedding aggregates information relevant to ego-motion planning. It is then broadcast and added to each Gaussian query, allowing planning-related context to further condition Gaussian refinement.

Then, spatio-temporal multi-head self-attention (MHSA) is applied among queries. The attention score between queries $q_i$ and $q_j$ accounts for both feature similarity and spatio-temporal distance:
\begin{equation}
    s_{ij} = \langle q_i, q_j \rangle - \lambda \, d_{4D}(p_i, p_j),
\end{equation}
where $q_i$ and $q_j$ denote query features, $p_i$ and $p_j$ are their 4D spatio-temporal coordinates computed by averaging the coordinates of the Gaussians associated with each query, $d_{4D}(\cdot,\cdot)$ is the normalized 4D coordinate distance, and $\lambda$ is a learnable scaling factor controlling the spatio-temporal bias, inspired by SparseBEV \cite{liu2023sparsebev}.

After obtaining the updated query representation, we predict parameter offsets for the Gaussians associated with each query and refine them in a residual manner. Let $K_l$ denote the number of Gaussians associated with a query at layer $l$, and let $\theta_k^{l}$ denote the parameters of the $k$-th Gaussian at this layer. The coarse-to-fine design increases $K_l$ across layers, so later layers can represent the future scene with finer granularity.

Since multiple Gaussians per query are generated at each layer, we first compute the mean parameters of the Gaussians from the previous layer:
\begin{equation}
\bar{\theta}^{\,l-1}=\frac{1}{K_{l-1}}\sum_{j=1}^{K_{l-1}}\theta_j^{\,l-1}.
\end{equation}

The current query then predicts an offset for each Gaussian,
% \begin{equation}
% \Delta\theta_k^{l}=f_k(q_i^{l}),
% \end{equation}
and the parameters of the Gaussians at layer $l$ are updated as
\begin{equation}
\theta_k^{l}=\bar{\theta}^{\,l-1}+f_k(q_i^{l}).
\end{equation}
where $f_k(\cdot)$ is the prediction head for the $k$-th Gaussian. Here, $\theta$ represents the Gaussian attributes, including position, time, duration, velocity, scale, orientation, and opacity.

After $L$ refinement layers, the updated anchors constitute the Gaussian field used for occupancy sampling.
\subsection{Continuous Spatio-Temporal Scene Sampling}

Each refined query is passed through a linear semantic head to generate semantic logits. All Gaussian anchors associated with the same query share these logits, encouraging semantic consistency within each query group.

For a target time $t_0$, we evaluate the contribution of every Gaussian according to Equation~\eqref{eq:before_agg}. The semantic logit at spatial location $x_0$ is then obtained by aggregating the Gaussian contributions:

\begin{equation}
    \alpha(x_0,t_0)
    =
    \sum_{i,j}
    w_{i,j}(x_0,t_0)\alpha_i,
\end{equation}

where $w_{i,j}$ is the contribution of the $j$-th Gaussian associated with query $i$, and $\alpha_i$ denotes the semantic logits predicted from that query. Because this operation depends only on the target time and the predicted Gaussian attributes, multiple timestamps can be evaluated independently and in parallel.

At a target time $t_0$, a Gaussian center may move outside the valid perception range. We clamp its time-dependent center to the perception bounds:
\begin{equation}
    \tilde{\mu}_i(t_0)
    =
    \operatorname{clip}\left(\mu_i(t_0), \mathbf{b}_{\min}, \mathbf{b}_{\max}\right),
\end{equation}
where $\mathbf{b}_{\min}$ and $\mathbf{b}_{\max}$ denote the lower and upper bounds of the perception range. The clipped center $\tilde{\mu}_i(t_0)$ is used for Gaussian-to-voxel sampling during both training and inference. Thus, an out-of-range Gaussian is placed at the nearest valid boundary, while its other attributes remain unchanged.

Meanwhile, the scene-aware planning embedding obtained after $L$ refinement layers is decoded by an MLP to predict the future ego trajectory for motion planning.
\begin{figure*}[t]
  \centering
  \includegraphics[width=\textwidth]{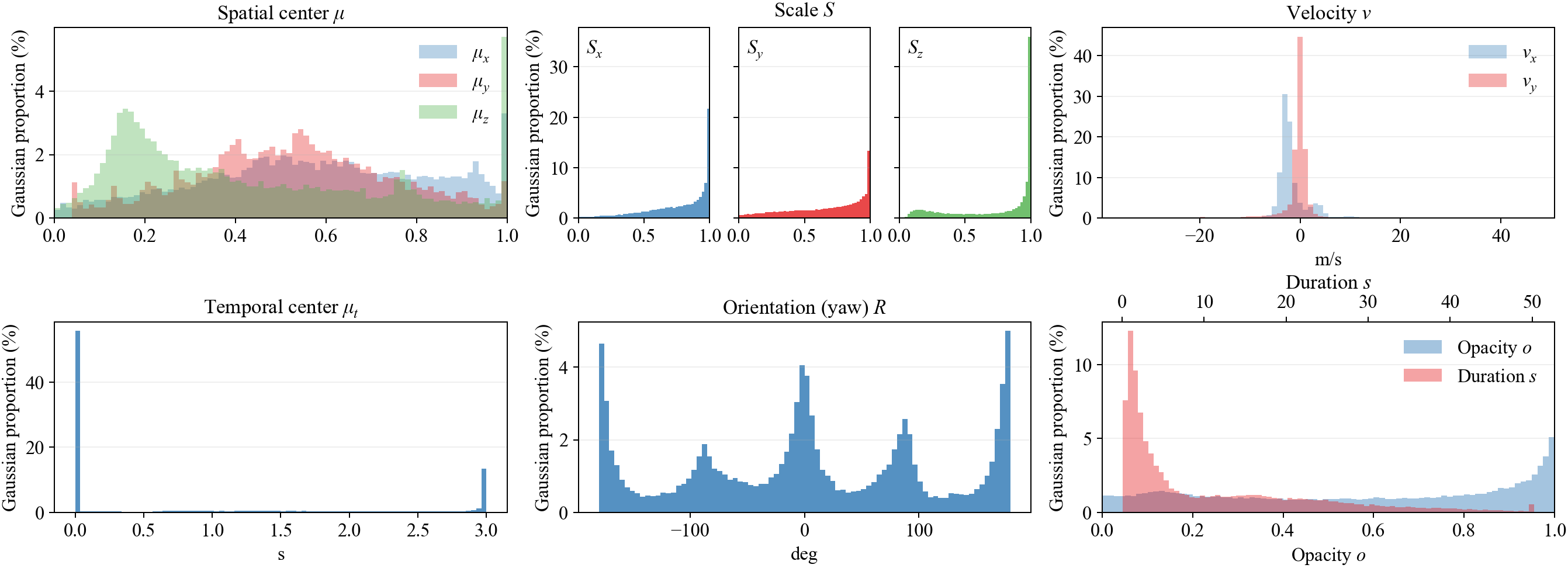}
  \caption{Parameter distributions for 48,000 predicted 4D Gaussians in a representative frame, covering spatial and temporal centers, scales, planar velocities, yaw angles, opacities, and durations.}
  \label{fig:gaussian_distributions}
\end{figure*}
\begin{table*}[t]
\centering
\setlength{\tabcolsep}{5pt}
\begin{tabular*}{\linewidth}{@{\extracolsep{\fill}}l|c|cccc|cccc|c@{}}
\toprule
\multirow{2}{*}{Method} & \multirow{2}{*}{Aux. Sup.} 
& \multicolumn{4}{c|}{mIoU~$\uparrow$} & \multicolumn{4}{c|}{IoU~$\uparrow$} & \multirow{2}{*}{FPS~$\uparrow$} \\
 &  & 1s & 2s & 3s & Avg & 1s & 2s & 3s & Avg &  \\
\midrule
OccWorld-T~\cite{occworld} & Sem. LiDAR & 4.68 & 3.36 & 2.63 & 3.56 & 9.32 & 8.23 & 7.47 & 8.34 & 2.8 \\
OccWorld-D~\cite{occworld} & 3D & 11.55 & 8.10 & 6.22 & 8.62 & 18.90 & 16.26 & 14.43 & 16.53 & 2.8 \\
OccLLaMA-F~\cite{occllama} & 3D & 10.34 & 8.66 & 6.98 & 8.66 & \textbf{25.81} & \textbf{23.19} & 19.97 & \textbf{22.99} & - \\
PreWorld~\cite{occsemi} & 2D+3D & 12.27 & 9.24 & 7.15 & 9.55 & 23.62 & 21.62 & 19.63 & 21.62 & 1.0 \\
DFIT-OccWorld~\cite{dfit-occworld} & 3D & 13.38 & 10.16 & 7.96 & 10.50 & 19.18 & 16.85 & 15.02 & 17.02 & - \\
GaussianAD~\cite{gaussianad} & 3D & 6.29 & 5.36 & 4.58 & 5.41 & 14.13 & 14.09 & 14.04 & 14.09 & - \\
SparseWorld~\cite{sparseworld} & 3D & \underline{14.93} & \underline{13.15} & 11.51 & \underline{13.20} & 22.96 & 22.10 & 21.05 & 22.03 & 8.0 \\
\midrule
Discrete 3D Gaussian & 3D & 14.43 & 13.02 & \underline{11.70} & 13.05 & 22.98 & 22.08 & \underline{21.12} & 22.06 & - \\
StreamOcc (Ours) & 3D & \textbf{15.28} & \textbf{13.76} & \textbf{12.10} & \textbf{13.71} & \underline{23.76} & \underline{22.67} & \textbf{21.23} & \underline{22.55} & 8.0 \\
\bottomrule
\end{tabular*}
\caption{4D occupancy forecasting performance on Occ3D-nuScenes. ``3D'' denotes 3D occupancy supervision, and our method is denoted as StreamOcc (Ours). For the forecasting metrics, the best results are highlighted in bold, and the second-best ones are underlined. Previously published baseline results are taken from the original papers.}
\label{tab:4d_occ}
\end{table*}
\begin{figure*}[ht]
  \centering
  \includegraphics[width=\linewidth]{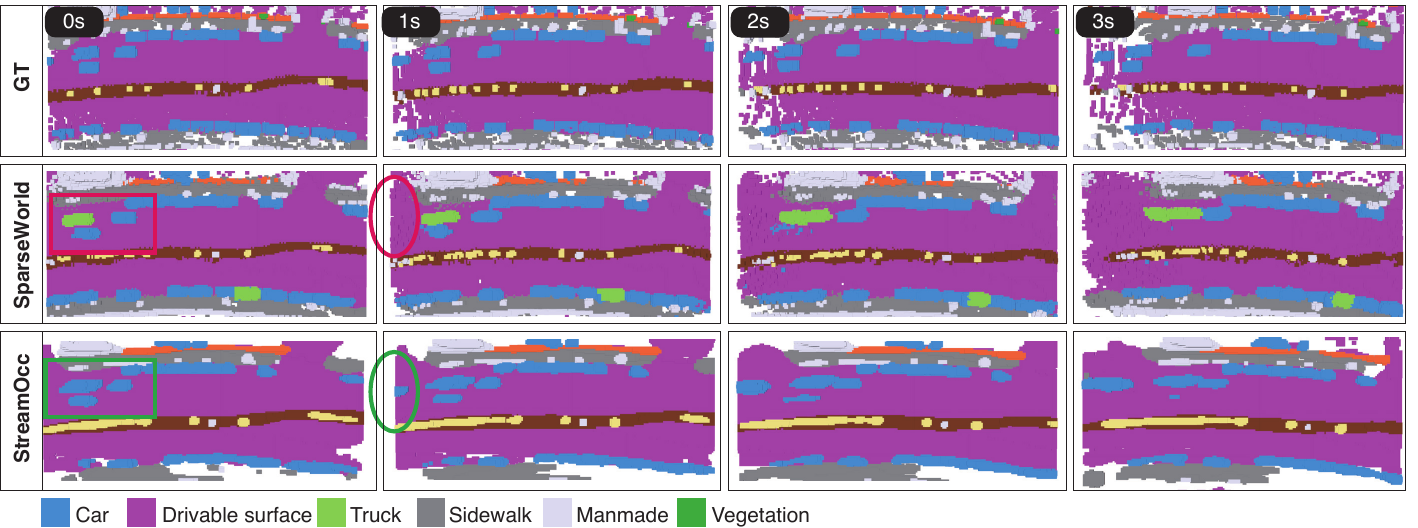}
  \caption{Visualization of the current and future 3-second ground truth and forecasts.}
  \label{fig:streamocc_vis}
\end{figure*}
\begin{table*}[t]
\centering
\setlength{\tabcolsep}{4pt}
\begin{tabular*}{\linewidth}{@{\extracolsep{\fill}}l|c|cccc|cccc@{}}
\toprule
\multirow{2}{*}{Method} & \multirow{2}{*}{Aux. Sup.} 
& \multicolumn{4}{c|}{L2 (m)~$\downarrow$} & \multicolumn{4}{c}{Collision Rate (\%)~$\downarrow$}\\
 &  & 1s & 2s & 3s & Avg & 1s & 2s & 3s & Avg \\
\midrule
UniAD~\cite{uniad} & Map \& Box \& Mot. \& Track \& Occ & 0.48 & 0.96 & 1.65 & 1.03 & \textbf{0.05} & \underline{0.17} & 0.71 & 0.31 \\
OccNet~\cite{occnet} & Map \& Box \& 3D Occ & 1.29 & 2.13 & 2.99 & 2.14 & 0.21 & 0.59 & 1.37 & 0.72\\
\midrule
OccWorld-D~\cite{occworld} & 3D Occ & 0.52 & 1.27 & 2.41 & 1.40 & 0.12 & 0.40 & 2.08 & 0.87 \\
OccLLaMA-F$\dagger$~\cite{occllama} & 3D Occ & 0.38 & 1.07 & 2.15 & 1.20 & \underline{0.06} & 0.39 & 1.65 & 0.70 \\
PreWorld$\dagger$~\cite{occsemi} & 2D \& 3D Occ & 0.22 & 0.30 & 0.40 & 0.31 & 0.21 & 0.66 & 0.71 & 0.53 \\
OccTENS-F~\cite{occtens} & 3D Occ & 0.39 & 1.02 & 1.96 & 1.12 & 0.08 & 0.25 & 1.12 & 0.48 \\
GaussianAD~\cite{gaussianad} & 3D Occ \& Map \& Box \& Mot. & 0.40 & 0.64 & 0.88 & 0.64 & 0.09 & 0.38 & 0.81 & 0.42 \\
GWM~\cite{gwm} & 3D Occ & 0.34 & 1.01 & 2.05 & 1.13 & 0.07 & 0.26 & 1.45 & 0.59 \\
SparseWorld~\cite{sparseworld} & 3D Occ & 0.49 & 0.94 & 1.47 & 0.97 & 0.18 & 0.78 & 1.88 & 0.95 \\
SparseWorld$\dagger$~\cite{sparseworld} & 3D Occ & \underline{0.19} & \underline{0.25} & \underline{0.36} & \underline{0.27} & 0.11 & 0.29 & \underline{0.46} & \underline{0.29} \\
\midrule
StreamOcc (Ours) & 3D Occ & 0.44 & 0.85 & 1.36 & 0.88 & 0.40 & 0.73 & 1.26 & 0.80 \\
StreamOcc$\dagger$ (Ours) & 3D Occ & \textbf{0.16} & \textbf{0.20} & \textbf{0.25} & \textbf{0.20} & 0.07 & \textbf{0.15} & \textbf{0.19} & \textbf{0.14} \\
\bottomrule
\end{tabular*}
\caption{Motion planning performance on Occ3D-nuScenes. Our method is denoted as StreamOcc (Ours). $\dagger$ indicates that ego state is applied during training and inference. The best results are highlighted in bold, and the second-best ones are underlined.}
\label{tab:traj}
\end{table*}

\subsection{Training Objectives}

The overall training objective of StreamOcc consists of the occupancy loss and the ego-trajectory loss:

\begin{equation}
\mathcal{L}_{\text{total}}
= \lambda_{\text{CE}}\mathcal{L}_{\text{CE}}
+ \mathcal{L}_{\text{Lovász}}
+ \lambda_{\text{traj}}\mathcal{L}_{\text{ego-traj}},
\end{equation}
where the loss weights are set to $\lambda_{\text{CE}}=10$ and $\lambda_{\text{traj}}=1$.

\noindent\textbf{Occupancy Loss.} The occupancy loss combines the standard voxel-wise multi-class cross-entropy loss with the Lovász-Softmax loss \cite{lovasz}. The ``others'' class is excluded when computing the Lovász loss.

\noindent\textbf{Ego-Trajectory Loss.} The ego-trajectory loss $\mathcal{L}_{\text{ego-traj}}$ enforces consistency of the predicted ego-vehicle trajectory and is formulated as an L2 loss:
\begin{equation}
\mathcal{L}_{\text{ego-traj}} = \frac{1}{T} \sum_{t=1}^{T} \| \hat{p}_t - p_t \|_2^2,
\end{equation}
where $\hat{p}_t$ and $p_t$ denote the predicted and ground-truth ego-vehicle positions at time step $t$, and $T$ denotes the number of future trajectory steps.

% \textbf{Occupancy Flow Loss.} Similarly, the occupancy flow loss $\mathcal{L}_{\text{flow}}$ is an L2 loss applied to the velocity-weighted predictions of 4D Gaussians:
% \begin{equation}
% \mathcal{L}_{\text{flow}} = \frac{1}{M} \sum_{x,t} \| \hat{v}(x,t) - v_{\text{occ}}(x,t) \|_2^2,
% \end{equation}
% where $\hat{v}(x,t)$ and $v_{\text{occ}}(x,t)$ denote the predicted and ground-truth occupancy flow at spatial-temporal location $(x,t)$, and $M$ is the number of locations considered.

% \FloatBarrier

\section{Experiments}
\subsection{Dataset and Metrics}
Experiments are conducted on the Occ3D-nuScenes \cite{occ3d} dataset, following the setup of previous 4D occupancy forecasting methods. The dataset comprises 700 training scenes and 150 validation scenes, sampled at 2 Hz. For each prediction, StreamOcc takes five multi-view frames spanning 2 s as input: the current frame and four preceding frames sampled at 0.5 s intervals. Each annotated frame is represented as a voxel grid of size $200 \times 200 \times 16$, with a voxel resolution of $0.4 \text{m} \times 0.4 \text{m} \times 0.4 \text{m}$. Occupancy annotations cover 18 classes, including one class representing empty space.

Following the standard evaluation protocol of prior studies \cite{occworld,renderworld,i2,dome}, we report occupancy IoU and semantic mIoU at future horizons of 1 s, 2 s, and 3 s, together with their averages. For ego-vehicle trajectory prediction, StreamOcc predicts six future trajectory points at 2 Hz over a 3 s horizon. We report the L2 displacement error and collision rate at 1 s, 2 s, and 3 s, together with their averages.
\subsection{Implementation Details}

The model is trained for 48 epochs on 8 NVIDIA L20 GPUs with a total batch size of 16. The inference speed of 8.0 FPS is measured on a single NVIDIA GeForce RTX 4090 GPU. We use the AdamW optimizer with an initial learning rate of $2\times10^{-4}$, linear warm-up, and cosine annealing.

We adopt 1,000 learnable queries for the standard model. The proposed 4D Gaussian Optimization module consists of 6 layers, with the number of Gaussians generated per query progressively increasing at each layer as ${1, 4, 16, 24, 32, 48}$.

For image feature extraction, we adopt ResNet-50 \cite{resnet} as the backbone. Visible masks are not used during either training or inference.
Following S2GO \cite{s2go}, we adopt a locality-aware implementation for efficient Gaussian-to-voxel aggregation.

% \subsection{Main Results}
% Comparison Experiments. 
% \textbf{4D Occupancy Forecasting.}
% Comparison Experiments (on NuScenes): 4D Forecasting (mIoU, IoU), 
% Efficiency (latency, memory),

% \textbf{Motion Planning.}
% Motion Planning (L2, collision rate).
\subsection{Main Results}

We evaluate the performance of StreamOcc on both 4D occupancy forecasting and motion planning tasks. Our comparisons include state-of-the-art baselines on the Occ3D-nuScenes dataset.

\noindent\textbf{4D Occupancy Forecasting.} StreamOcc achieves the best mIoU at all forecasting horizons and the best average mIoU, with particularly strong performance at 2 s and 3 s, as shown in Table~\ref{tab:4d_occ}. It also ranks second in average occupancy IoU and achieves the best IoU at 3 s, demonstrating strong long-horizon performance in both semantic and binary occupancy forecasting while maintaining a competitive inference speed of 8.0 FPS. The Discrete 3D Gaussian baseline uses the same settings as StreamOcc, with the sole change that it predicts 3D Gaussians independently at each timestamp.

\noindent\textbf{Motion Planning.} As shown in Table~\ref{tab:traj}, with ego-state input, StreamOcc$\dagger$ achieves the lowest average L2 error of 0.20 m and the lowest average collision rate of 0.14\%. These results demonstrate that the unified scene representation, together with ego-state conditioning, provides effective information for ego-trajectory prediction.

Overall, StreamOcc achieves strong semantic occupancy forecasting, particularly at longer horizons, while supporting accurate ego-trajectory prediction with a low collision rate.

%% 更多帧的模型可以和sparseworld比指标和fps

% \subsection{Ablation Study}
% Abation Study.

% \textbf{Effect of 4D Gaussian Number.}
% Ablation Experiments (on NuScenes): Components of Stream4DOcc (mIoU, IoU); the Number of Gaussians (latency, memory, mIoU, IoU); the Attributes of Gaussians (velocity, rots/yaw ...) (mIoU, IoU); Pretraining; Grouping Gaussians.

% \textbf{Effect of 4D Gaussian Attribute Design.}

% \textbf{Effect of Stream4DOcc Components.}
\subsection{Ablation Study}
We perform ablation experiments on Occ3D-nuScenes to evaluate different design choices in StreamOcc. The results are reported in terms of mIoU and IoU for 4D occupancy forecasting.

\noindent\textbf{Effect of 4D Gaussian Number.} 
Table~\ref{tab:gaussian_number} studies the number of queries and the number of Gaussians associated with each query. Increasing the number of queries consistently improves both semantic and binary occupancy forecasting, demonstrating the benefit of richer semantic context and broader spatial coverage. Moreover, under the same total Gaussian budget, distributing Gaussians across more independent queries yields clearly better occupancy performance than assigning more Gaussians to each query. This result confirms that semantic diversity across queries is more beneficial than increasing the number of geometric anchors that share the same semantic logits. Across all configurations, the trajectory error remains stable and the collision rate stays consistently low, indicating that the planning performance is robust to the Gaussian configuration.

\noindent\textbf{Effect of 4D Gaussian Attribute Design.} 
We evaluate different rotation and velocity parameterizations in Table~\ref{tab:gaussian_attributes}. Planar rotation models orientation around the vertical axis, while planar velocity constrains motion to the horizontal plane. Their 3D counterparts allow unconstrained rotation and motion in space. The planar design reduces Gaussian degrees of freedom while preserving performance.

\begin{table}[htbp]
  \centering
  \setlength{\tabcolsep}{3pt}
  \begin{tabular}{@{}cc|cc|cc@{}}
    \toprule
    Queries & G/Q & mIoU~$\uparrow$ & IoU~$\uparrow$ & L2 (m)~$\downarrow$ & Coll. (\%)~$\downarrow$\\
    \midrule
    500  & 48 & 12.71 & 21.56 & 0.20 & 0.20 \\
    500  & 96 & 12.43 & 21.62 & 0.20 & 0.12 \\
    1000 & 48 & 13.71 & 22.55 & 0.20 & 0.14 \\
    2000 & 48 & 13.82 & 22.74 & 0.20 & 0.17 \\
    \bottomrule
  \end{tabular}
  \caption{Ablation study on the number of 4D Gaussians. G/Q denotes the number of Gaussians associated with each query in the last refinement layer.}
  \label{tab:gaussian_number}
\end{table}
\begin{table}[htbp]
  \centering
  \setlength{\tabcolsep}{3pt}
  \begin{tabular}{cc|cc|cc}
    \toprule
    Rot. & Vel. & mIoU~$\uparrow$ & IoU~$\uparrow$ & L2 (m)~$\downarrow$ & Coll. (\%)~$\downarrow$ \\
    \midrule
    3D & Planar & 13.72 & 22.52 & 0.20 & 0.18\\
    Planar & 3D & 13.72 & 22.54 & 0.20 & 0.18\\
    Planar & Planar & 13.71 & 22.55 & 0.20 & 0.14\\
    \bottomrule
  \end{tabular}
  \caption{Ablation study on 4D Gaussian attribute design.}
  \label{tab:gaussian_attributes}
\end{table}

\noindent\textbf{Effect of Model Components.} 
We analyze the contributions of ego-state input, trajectory supervision, and the 4D distance used to compute attention scores in StreamOcc. In the ego-state ablation, the original encoding is replaced with an all-zero input of the same dimensionality. 
The results are reported in Table~\ref{tab:components}.

Ego-state input provides an explicit global motion reference for aligning 4D Gaussians in the ego-centric coordinate system, leading to substantial improvements in both occupancy forecasting and motion planning. Trajectory supervision further improves occupancy performance
by encouraging the planning embedding to extract motion-relevant scene information through cross-attention. 
The resulting scene-aware embedding is injected into the Gaussian queries and provides auxiliary motion-aware supervision for Gaussian refinement. Incorporating temporal proximity through the 4D distance improves occupancy forecasting and reduces the collision rate compared with using spatial distance alone. The full model achieves the best mIoU and IoU together with
the lowest collision rate, demonstrating the complementary benefits of these components.

\noindent\textbf{Occupancy Sampling at Intermediate Timestamps.}
To evaluate temporal query flexibility, we supervise occupancy only at 0, 1, 2, and 3\,s and trajectories over the corresponding intervals. At inference, the learned 4D field is queried at 0.5\,s intervals without retraining or additional occupancy supervision. For the Discrete 3D Gaussian baseline, we obtain occupancy predictions at intermediate timestamps by interpolating between adjacent supervised timestamps. As shown in 
Table~\ref{tab:intermediate_sampling}, StreamOcc's performance at the unsupervised timestamps varies smoothly between neighboring supervised timestamps. At each intermediate timestamp, the interpolated predictions from the Discrete 3D Gaussian baseline yield substantially lower mIoU and IoU than at 
either neighboring supervised timestamp. This result demonstrates that StreamOcc supports higher-frequency occupancy forecasting beyond the temporal resolution used for training.
\subsection{Analysis and Visualizations}
\noindent\textbf{Learned Gaussian Parameters.}
Figure~\ref{fig:gaussian_distributions} reveals boundary-concentrated spatial and temporal centers, suggesting that the model allocates more primitives near the boundaries of the predefined perception range and forecasting interval, where scene content undergoes stronger transitions. The lateral velocity $v_y$ is approximately symmetric around zero, whereas $v_x$ is biased toward the negative direction, consistent with 
\begin{table}[!htbp]
\centering
\setlength{\tabcolsep}{3pt}
\begin{tabular}{l|cc|cc}
\toprule
Setting & mIoU~$\uparrow$ & IoU~$\uparrow$ & L2 (m)~$\downarrow$ & Coll. (\%)~$\downarrow$ \\
\midrule
w/o Traj. Sup. & 13.46 & 22.31 & - & - \\
w/o Ego State & 11.41 & 20.90 & 0.88 & 0.80\\
3D Distance & 13.44 & 22.28 & 0.20 & 0.27\\
Full & 13.71 & 22.55 & 0.20 & 0.14\\
\bottomrule
\end{tabular}
\caption{Ablation study on model components.}
\label{tab:components}
\end{table}
\begin{table}[!htbp]
\centering
\small
\setlength{\tabcolsep}{0.5mm}
\begin{tabular*}{\columnwidth}{@{\extracolsep{\fill}}llccccccc@{}}
\toprule
Method & Metric & $0^\dagger$ & 0.5 & $1^\dagger$ & 1.5 & $2^\dagger$ & 2.5 & $3^\dagger$ \\
\midrule
\multirow{2}{*}{D3G}
  & mIoU & 14.79 & 10.40 & 12.98 & 10.29 & 11.74 &  8.74 & 10.26 \\
  & IoU  & 23.10 & 20.17 & 22.28 & 19.31 & 21.27 & 17.79 & 19.63 \\
\midrule
\multirow{2}{*}{Ours}
  & mIoU & 15.10 & 14.66 & 13.81 & 13.10 & 12.52 & 11.92 & 10.90 \\
  & IoU  & 23.39 & 23.30 & 22.86 & 22.38 & 21.87 & 21.23 & 20.08 \\
\bottomrule
\end{tabular*}
\caption{Occupancy forecasting at 2\,Hz over 0--3\,s. D3G denotes Discrete 3D Gaussian. Occupancy supervision is provided only at timestamps marked by $\dagger$.}
\label{tab:intermediate_sampling}
\end{table}
the backward relative motion of the surrounding scene in the ego-centric coordinate system.

\noindent\textbf{Qualitative Results.}
We present qualitative comparisons with SparseWorld \cite{sparseworld} to validate the effectiveness of StreamOcc.
As illustrated in Fig.~\ref{fig:streamocc_vis}, SparseWorld produces semantic misclassifications in the boxed regions. Moreover, in the circled regions, it fails to predict vehicles that newly enter the perception range at future timestamps. In contrast, StreamOcc correctly preserves the semantic categories and effectively anticipates these newly appearing scene elements throughout the forecasting horizon. These results demonstrate the effectiveness and consistency of StreamOcc's continuous temporal modeling.

\section{Conclusion}

We introduced StreamOcc, a direct 4D field modeling framework for vision-based occupancy forecasting. Instead of generating future states through autoregressive latent transitions or motion propagation, StreamOcc learns a continuous spatio-temporal representation with 4D Gaussian primitives, enabling direct and flexible occupancy sampling at arbitrary timestamps. By decoupling future scene modeling from occupancy prediction, StreamOcc provides an efficient alternative for long-term forecasting and supports ego-trajectory prediction through a unified scene representation. Experiments on Occ3D-nuScenes demonstrate that StreamOcc achieves competitive forecasting and planning performance with efficient inference. Moreover, the learned 4D field exhibits strong temporal flexibility by generalizing to timestamps beyond the training set.

\noindent\textbf{Limitations and Future Work.}
StreamOcc uses a fixed primitive budget that cannot adapt to scene complexity, while Gaussian-to-voxel sampling becomes more expensive at larger scales and resolutions. Evaluation is also constrained by discretely annotated frames. Future work will explore adaptive primitive allocation, efficient sampling, and denser temporal evaluation.
\section*{Acknowledgments}
This work was supported by the Key Research and Development Program of Xinjiang Uyghur Autonomous Region (Grant No.~2025B01001) and the Industry-University-Research Innovation Fund for Chinese Universities under Grant 2024HT023.

\bibliography{aaai2027}

\end{document}